%% file: main.tex
\pdfoutput=1
\documentclass[letterpaper, 10 pt, conference]{ieeeconf}

\IEEEoverridecommandlockouts
\makeatletter
\@ifundefined{IEEEkeywords}{\newenvironment{IEEEkeywords}{\keywords}{\endkeywords}}{}
\makeatother

\usepackage{amsmath,amssymb,amsfonts}

\usepackage{amsthm}
\usepackage{bm}
\usepackage{mathtools}
\usepackage[protrusion=false]{microtype}

\usepackage{graphicx}
\graphicspath{{figures/}}
\usepackage{stfloats}
\usepackage{booktabs}
\usepackage{multirow}
\usepackage{array}
\usepackage{xcolor}
\usepackage[nocompress]{cite}
\makeatletter
\let\NAT@parse\undefined
\makeatother
\usepackage[hidelinks]{hyperref}
\hypersetup{
  pdftitle={Minimally Intrusive Distribution Regularization for End-to-End Latent World Models},
  pdfauthor={Zhongliang Yu, Xiqiao Zhao}
}

\newtheorem{proposition}{Proposition}

\DeclareMathOperator{\tr}{tr}
\DeclareMathOperator{\Cov}{Cov}

\DeclareMathOperator{\eRank}{eRank}
\DeclareMathOperator{\rank}{rank}
\DeclareMathOperator{\EP}{EP}
\DeclareMathOperator{\Haar}{Haar}

\newcommand{\R}{\mathbb{R}}
\newcommand{\E}{\mathbb{E}}
\newcommand{\Sphere}{\mathbb{S}}
\newcommand{\I}{\bm{I}}
\newcommand{\1}{\bm{1}}
\newcommand{\0}{\bm{0}}
\newcommand{\Lpred}{\mathcal{L}_{\mathrm{pred}}}
\newcommand{\Lreg}{\mathcal{L}_{\mathrm{reg}}}

\newcommand{\LMIG}{\mathcal{L}_{\mathrm{MIGReg}}}

\title{\LARGE \bf
Minimally Intrusive Distribution Regularization for End-to-End Latent World Models
}

\author{\authorblockN{Zhongliang Yu$^{*}$ and Xiqiao Zhao}
\authorblockA{School of Automation, Chongqing University\\
$^{*}$Corresponding author}}

\begin{document}

\maketitle
\thispagestyle{plain}
\pagestyle{plain}

\input{sections/00_abstract}
\input{sections/index_terms}
\input{sections/01_introduction}
\input{sections/02_related_work}
\input{sections/03_method}
\input{sections/04_experiments}
\input{sections/05_conclusion}

{\emergencystretch=1.5em\hbadness=3000
\bibliographystyle{IEEEtran}
\bibliography{references}}

\end{document}

%% file: sections/00_abstract.tex
\begin{abstract}
End-to-end latent world models learn forward environment dynamics directly from raw pixels without decoders, rewards, or frozen vision backbones, enabling robotic planning and control.
Without explicit regularization, however, joint encoder--predictor training collapses to trivial constant embeddings, so end-to-end world models typically rely on distribution regularization to prevent collapse.
Because a distribution regularizer carries no dynamics semantics, this creates a fundamental conflict with forward prediction: weak constraints fail to prevent collapse, whereas overly strong constraints or noisy regularization gradients interfere with dynamics learning and degrade control performance.
To prevent collapse while interfering as little as possible with forward dynamics prediction, we propose Minimally Intrusive Gaussian Regularization (MIGReg), a modular regularizer with zero trainable parameters: Orthogonal Subspace Splitting (OSS) reduces over-constraint and preserves representational freedom for the predictor, while Rotated Orthogonal Frames (ROF4d) provide stable, low-variance regularization gradients at lightweight cost.
We theoretically establish representation-scale conservation and effective-dimensionality bounds under orthogonal subspace regularization, clarifying how this structure prevents collapse without global over-constraint, and formulate a practical guideline for matching subspace dimensionality to task physical coupling.
Across four visual control benchmarks, MIGReg consistently improves zero-shot planning accuracy, cross-seed stability, and physical state readout over prior Gaussian-regularized baselines without extra memory overhead, and transfers directly to static-image classification and semantic segmentation.
\end{abstract}

%% file: sections/index_terms.tex

%% file: sections/01_introduction.tex
\section{Introduction}
\label{sec:intro}

Learning visual world models from interaction trajectories enables robotic agents to predict and plan ahead~\cite{hafner2025dreamerv3,guo2026flowdreamer}.
In particular, offline, reward-free latent world models support zero-shot model predictive control (MPC) from pixels without online interaction or reward shaping.
Unlike pixel-reconstruction models or systems built on large frozen vision backbones such as DINO-WM~\cite{zhou2025dinowm}, end-to-end joint-embedding predictive architectures (JEPAs) such as LeWorldModel (LeWM)~\cite{maes2026lewm} jointly train a lightweight pixel encoder and a latent predictor from raw frames.
Without decoders or frozen encoders, however, minimizing latent prediction error $\Lpred$ alone causes representation collapse toward constant embeddings and therefore requires an anti-collapse regularizer such as the Sketched Isotropic Gaussian Regularizer (SIGReg) from LeJEPA~\cite{balestriero2025lejepa,maes2026lewm}.

\begin{figure}[t]
  \centering
  \includegraphics{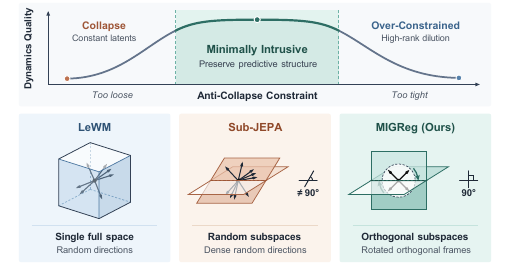}
  \caption{Minimally intrusive distribution regularization: (top) trade-off between collapse and over-constraint; (bottom) geometric contrast of LeWM~\cite{maes2026lewm}, Sub-JEPA~\cite{zhao2026subjepa}, and MIGReg.}
  \label{fig:motivation}
\end{figure}

This setting creates the core trade-off in Fig.~\ref{fig:motivation} (top): a distribution regularizer carries no information about environment dynamics, so weak regularization permits collapse and overly tight constraints or noisy gradients distort learned dynamics.
Homeostatic regulation in cortical circuits offers a useful design principle.
Because positive-feedback Hebbian plasticity can drive neural activity toward silence or runaway saturation~\cite{turrigiano2004homeostatic}, biological circuits use negative-feedback mechanisms such as multiplicative synaptic scaling to keep activity non-degenerate without erasing task-shaped synaptic structure~\cite{turrigiano2008selftuning}.
Recent theory also constructs global counterexamples showing that strict full-space Gaussian matching can actively reward retaining task-irrelevant nuisance variations~\cite{xu2026goodviews}.
Motivated by these observations, we advocate \emph{minimally intrusive distribution regularization}: imposing only the constraint needed to prevent collapse while interfering as little as possible with dynamics learning, so that forward prediction governs the latent space.

Analyzing sliced Gaussian regularization through its outer space structure and inner projection layout clarifies the limitations of prior work.
Single full-space (SFS) isotropy in LeWM forces low-dimensional control manifolds to expand across high-rank directions, which can dilute primary control variables~\cite{xu2026goodviews} and distort unweighted Euclidean planning distances~\cite{kang2026anisowm}.
Functional or predictive factorization methods such as SD-JEPA~\cite{thil2026sdjepa} and JEPA-Anything~\cite{cui2026jepaanything} alter LeWM's single-regularizer interface via auxiliary losses, extra predictor branches, or modified planning metrics.
Sub-JEPA~\cite{zhao2026subjepa} keeps this interface using $K$ overlapping random subspaces (RSS), yet independent per-block initialization creates inter-subspace overlap and uneven coverage; this admits low-norm shortcuts that nearly halve the covariance trace.
Replicating $1024$ random directions per block (Rand1024) also causes $O(K)$ memory growth, and naively trimming directions injects gradient variance that degrades contact-rich manipulation.

To resolve these limitations jointly, we propose Minimally Intrusive Gaussian Regularization (\textbf{MIGReg}), which coordinates outer subspace geometry and inner projection sampling (Fig.~\ref{fig:motivation}, bottom).
MIGReg integrates directly with standard JEPA backbones and cross-entropy method (CEM) planning, and is discarded at deployment.
Outer Orthogonal Subspace Splitting (\textbf{OSS}) partitions $\R^D$ into $K$ frozen mutually orthogonal $d$-dimensional blocks ($Kd=D$); it gives uniform full-space coverage, conserves trace, sets an analytical effective-rank floor $d$, and leaves cross-block covariances free.
Inner Rotated Orthogonal Frames (\textbf{ROF4d}) pre-optimizes four orthonormal bases via offline quartic-potential repulsion and rotates them per step via Haar sampling, preserving spherical unbiasedness while lowering gradient variance across a $K$-independent $4D$ direction layout.

Our contributions are threefold:
\begin{itemize}
  \item \textbf{Method:} We introduce MIGReg, a drop-in regularizer combining OSS and ROF4d that resolves full-space over-constraint, overlapping-subspace shortcuts, and the trade-off between gradient noise and $O(K)$ memory growth.
  \item \textbf{Theory and Granularity Rule:} We prove covariance trace conservation and $d \le \eRank(\Sigma) \le D$ under OSS (Proposition~\ref{prop:oss}), constructively show that any inter-subspace overlap admits low-trace solutions, and establish a two-regime granularity rule matching subspace dimension $d$ to task physical coupling.
  \item \textbf{Empirical Validation:} Across four visual control benchmarks, MIGReg improves zero-shot planning accuracy and cross-seed stability over LeWM and Sub-JEPA, sharpens physical orientation readout in contact-rich manipulation, keeps memory and step time constant with $K$, and transfers to static-image classification, few-shot readout, and semantic segmentation.
\end{itemize}

%% file: sections/02_related_work.tex
\section{Related Work}
\label{sec:related}

Visual world models have evolved along two parallel lines.
Observation-reconstruction and generative models decode pixels or synthesize frames, spanning video-episode autoencoders~\cite{rothfuss2018episodic}, linear-oscillator latent dynamics~\cite{liu2026nlon}, recurrent DreamerV3~\cite{hafner2025dreamerv3}, and flow-guided diffusion in FlowDreamer~\cite{guo2026flowdreamer}.
Although these approaches avoid encoder collapse, they spend capacity on background appearance and add pixel-decoding, generative, or auxiliary reward and motion-supervision overhead.
Reconstruction-free latent predictive models instead learn forward dynamics in compact latent spaces for look-ahead control, from reward-driven TD-MPC2~\cite{hansen2024tdmpc2} to offline, reward-free JEPA world models that execute zero-shot latent MPC from pixels, where latent geometry governs planning quality.

Without decoders or rewards, joint encoder--predictor training faces representation collapse.
Earlier reconstruction-free methods either froze large pretrained visual backbones such as DINO-WM~\cite{zhou2025dinowm} at high feature-extraction and multi-patch cost, or relied on multi-term objectives such as PLDM~\cite{sobal2025pldm}, which inherits VICReg~\cite{bardes2022vicreg} variance--invariance--covariance balancing with competing loss weights.
Using SIGReg from LeJEPA~\cite{balestriero2025lejepa}, LeWM~\cite{maes2026lewm} stabilized end-to-end pixel training with one-step prediction and a single sliced Gaussian regularizer, but introduced full-space isotropic over-constraint~\cite{xu2026goodviews,kang2026anisowm}.

Recent extensions of LeWM follow two main directions.
One line alters the training objective or model interface: action-centric SMWM~\cite{ivashkov2026smwm} replaces distribution matching with inverse dynamics (which requires action-labeled transitions and action identifiability), and factorization methods change the architecture.
SD-JEPA~\cite{thil2026sdjepa} splits coordinates into a triplet-supervised progression block and a SIGReg content block (proving gradient-support orthogonality without a split-size rule), and JEPA-Anything~\cite{cui2026jepaanything} learns soft-orthogonal projectors with separate predictors and pseudoinverse synthesis (analyzing reconstruction conditioning rather than rank bounds).
A second line keeps the single-regularizer interface.
In the full space, QQWorld~\cite{yu2026qqworld} and VISReg~\cite{wu2026visreg} replace the Epps--Pulley (EP) normality test with quantile matching or decoupled scale--shape sketching, and AnisoWM~\cite{kang2026anisowm} learns diagonal target covariances; all retain global full-space constraints or trainable parameters.
Closest to us, Sub-JEPA~\cite{zhao2026subjepa} introduces $K$ overlapping RSS blocks under this interface, yet inter-block overlap causes uneven coverage and trace compression while replicating $1024$ directions per block incurs $O(K)$ memory growth.
MIGReg preserves this drop-in interface while uniting provable spectral bounds from frozen OSS with low-variance $4D$ sampling from ROF4d.

%% file: sections/03_method.tex
\section{Method}
\label{sec:method}

\begin{figure*}[t]
  \centering
  \includegraphics{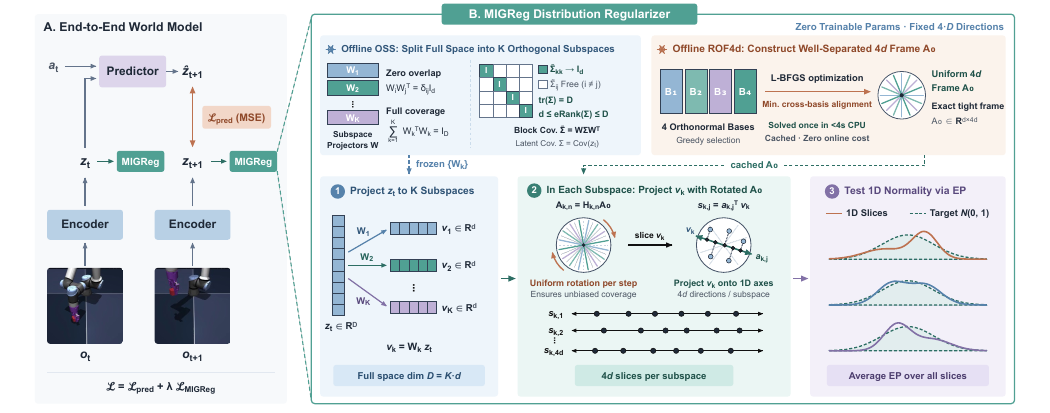}
  \caption{Overview of MIGReg inside an end-to-end latent world model. (A)~World-model backbone. (B)~Modular regularizer pairing OSS and ROF4d, applied only during training and discarded at deployment.}
  \label{fig:architecture}
\end{figure*}

MIGReg structures distribution regularization for end-to-end latent world models by pairing outer Orthogonal Subspace Splitting (OSS) with inner Rotated Orthogonal Frames (ROF4d) under 1D normality testing (Fig.~\ref{fig:architecture}).
This design decouples anti-collapse geometry from the encoder, predictor, and CEM planner, incurring zero inference overhead.
We present the latent setup (Section~\ref{sec:prelim}), outer orthogonal subspace splitting and spectral bounds (Section~\ref{sec:oss}), and inner rotated orthogonal frames (Section~\ref{sec:rof}).

\subsection{Preliminaries}
\label{sec:prelim}

We consider offline, reward-free latent world modeling from pre-collected trajectories $\mathcal{D} = \{(o_{1:T}, a_{1:T})\}$ of raw pixel observations $o_t$ and continuous actions $a_t$, without rewards or task labels.
As shown in Fig.~\ref{fig:architecture}(A), a shared encoder $f_\theta$ maps each frame to a latent state $\bm{z}_t = f_\theta(o_t) \in \R^D$, and an action-conditioned predictor $g_\phi$ forecasts the next latent $\hat{\bm{z}}_{t+1} = g_\phi(\bm{z}_{t-L+1:t}, a_{t-L+1:t})$ from an $L$-step history.
Training matches $\hat{\bm{z}}_{t+1}$ to $\bm{z}_{t+1} = f_\theta(o_{t+1})$ via one-step latent MSE $\Lpred = \frac{1}{D}\|\hat{\bm{z}}_{t+1} - \bm{z}_{t+1}\|_2^2$ without pixel reconstruction, plus an anti-collapse regularizer $\Lreg$:
\begin{equation}
  \mathcal{L} = \Lpred + \lambda \Lreg,
  \label{eq:total_loss}
\end{equation}
with $\lambda = 0.09$ for world models.
At test time, $\Lreg$ is removed: $f_\theta$ encodes the current and goal frames into $\R^D$, and zero-shot CEM rolls out $g_\phi$ over candidate actions to minimize Euclidean distance to the goal latent.
LeWM~\cite{maes2026lewm} sets $\Lreg$ to SIGReg~\cite{balestriero2025lejepa}, projecting each batch of $B$ clips onto $M=1024$ random directions on $\Sphere^{D-1}$ and averaging the 1D EP normality statistic $\EP(\cdot)$~\cite{epps1983test}, computed over the $B$ samples, across time steps and directions.

\subsection{Outer Layer: Orthogonal Subspace Splitting (OSS)}
\label{sec:oss}

Full-space isotropy forces all latent dimensions to be uncorrelated, while overlapping random subspaces over-weight shared directions.
OSS resolves both by partitioning $\R^D$ into $K$ mutually orthogonal $d$-dimensional subspaces ($Kd = D$): each block is regularized independently toward an isotropic Gaussian to prevent collapse, while cross-block correlations remain unconstrained for dynamics learning.
Concretely, OSS draws one random $D \times D$ orthogonal matrix offline, freezes it as a buffer, and splits its rows without overlap into $K$ blocks $\{\bm{W}_k \in \R^{d \times D}\}_{k=1}^K$ satisfying
\begin{equation}
  \bm{W}_i \bm{W}_j^\top = \delta_{ij}\I_d, \qquad
  C \triangleq \sum_{k=1}^K \bm{W}_k^\top \bm{W}_k = \I_D.
  \label{eq:oss_def}
\end{equation}
These conditions enforce zero overlap and uniform second-order coverage across $\R^D$~\cite{kutyniok2007fusion}; each block $\bm{v}_k = \bm{W}_k \bm{z}$ is pushed toward $\mathcal{N}(\0,\I_d)$ while off-diagonal covariances $\Sigma_{ij} = \bm{W}_i \Sigma \bm{W}_j^\top$ ($i \neq j$) remain free.

Let $\Sigma = \Cov(\bm{z}) \succeq 0$ have eigenvalues $\lambda_1 \ge \dots \ge \lambda_D \ge 0$.
We track two complementary spectral invariants.
The \emph{covariance trace} $\tr(\Sigma) = \sum_{i=1}^D \lambda_i = \E[\|\bm{z}-\bar{\bm{z}}\|_2^2]$ has isotropic reference $D$.
For $\tr(\Sigma) > 0$, the scale-invariant \emph{effective rank}~\cite{roy2007erank} is defined via $p_i = \lambda_i / \tr(\Sigma)$ and Shannon entropy $\mathcal{H}(p) = -\sum_{i=1}^D p_i \ln p_i$ as $\eRank(\Sigma) = \exp(\mathcal{H}(p)) \in [1, D]$.

\begin{proposition}[Trace Conservation and Spectral Bounds]
\label{prop:oss}
Stack the frozen OSS blocks as $\bm{W} = [\bm{W}_1^\top,\dots,\bm{W}_K^\top]^\top \in O(D)$ ($Kd=D$) and define the orthogonally similar block covariance $\tilde{\Sigma} = \bm{W}\Sigma\bm{W}^\top$ with blocks $\Sigma_{ij} = \bm{W}_i \Sigma \bm{W}_j^\top$.
If $\Sigma_{kk} = \I_d$ for all $k=1,\dots,K$ and off-diagonal blocks $\Sigma_{ij}$ ($i \neq j$) are arbitrary subject to $\tilde{\Sigma} \succeq 0$, then
\begin{equation}
  \tr(\Sigma) = D \qquad \text{and} \qquad d \le \eRank(\Sigma) \le D.
  \label{eq:prop1}
\end{equation}
\end{proposition}

\begin{proof}
Orthogonal similarity $\bm{W} \in O(D)$ preserves eigenvalues and trace, so $\tr(\Sigma) = \tr(\tilde{\Sigma}) = \sum_{k=1}^K \tr(\Sigma_{kk}) = Kd = D$.
With centered sub-vectors $\tilde{\bm{v}}_k = \bm{W}_k(\bm{z}-\bar{\bm{z}})$ and any partitioned unit vector $\bm{u} = (\bm{u}_1^\top,\dots,\bm{u}_K^\top)^\top \in \R^D$, applying covariance Cauchy--Schwarz to $\bm{u}_i^\top \tilde{\bm{v}}_i$ and $\bm{u}_j^\top \tilde{\bm{v}}_j$ followed by Cauchy--Schwarz over $k$ gives
\begin{equation}
\begin{aligned}
  \bm{u}^\top \tilde{\Sigma}\bm{u}
  &\le \Bigl({\textstyle\sum_k} \sqrt{\lambda_{\max}(\Sigma_{kk})}\,\|\bm{u}_k\|_2\Bigr)^{\!2} \\
  &\le {\textstyle\sum_k} \lambda_{\max}(\Sigma_{kk}),
\end{aligned}
  \label{eq:lmax_bound}
\end{equation}
so~\eqref{eq:lmax_bound} implies $\lambda_{\max}(\Sigma) = \lambda_{\max}(\tilde{\Sigma}) \le \sum_{k=1}^K \lambda_{\max}(\Sigma_{kk})$.
Since $1/p_i \ge \tr(\Sigma)/\lambda_{\max}(\Sigma)$ for all $p_i > 0$,
\begin{equation}
  \mathcal{H}(p)
  \ge \ln\frac{\tr(\Sigma)}{\lambda_{\max}(\Sigma)}
  \ge \ln\frac{\sum_k \tr(\Sigma_{kk})}{\sum_k \lambda_{\max}(\Sigma_{kk})}.
  \label{eq:entropy_bound}
\end{equation}
Combining~\eqref{eq:entropy_bound} with $\mathcal{H}(p) \le \ln D$ and exponentiating gives $\eRank(\Sigma) \ge \tr(\Sigma)/\sum_k \lambda_{\max}(\Sigma_{kk})$; substituting $\Sigma_{kk} = \I_d$ proves $d \le \eRank(\Sigma) \le D$.
Upper equality holds iff $\Sigma = \I_D$ (uncorrelated blocks).
Since $\tr(\tilde{\Sigma}) = Kd$ and $\lambda_{\max}(\tilde{\Sigma}) \le K$, lower equality holds iff all nonzero eigenvalues equal $K$, i.e., $\rank(\tilde{\Sigma}) = d$, where the $K$ centered blocks are orthogonal copies of one another.
\end{proof}

By contrast, overlapping subspaces count shared-direction variance across multiple blocks, letting the encoder meet each marginal penalty at a smaller total norm.
For $K$ row-orthonormal blocks with $Kd=D$ and pairwise overlap $\rho_{ij} \triangleq \|\bm{W}_i \bm{W}_j^\top\|_F^2 / d$ (for Sub-JEPA's RSS, $\E[\rho_{ij}] = 1/K > 0$), the coverage operator $C$ departs from $\I_D$ with $\lambda_{\max}(C) > 1$, so $\tr(C\Sigma) = D$ relaxes the necessary trace floor to $\tr(\Sigma) \ge D/\lambda_{\max}(C) < D$.
Whenever overlap is nonzero, strictly lower-trace feasible solutions always exist: if $\bm{W} \in \R^{D \times D}$ is full rank with $\bm{\Gamma} = \bm{W}\bm{W}^\top \succ 0$ and $\bm{M} \neq \0$ is the off-diagonal-block part of $\bm{\Gamma}^{-1}$, then for small $t > 0$, $\Sigma_t = \bm{W}^{-1}(\bm{\Gamma} - t\bm{M})\bm{W}^{-\top} \succ 0$ preserves $\bm{W}_k \Sigma_t \bm{W}_k^\top = \I_d$ at $\tr(\Sigma_t) = D - t\|\bm{M}\|_F^2 < D$; if $\bm{W}$ is singular, $\Sigma_t = \I_D - t\bm{y}\bm{y}^\top$ for unit $\bm{y} \in \ker(\bm{W})$ ($0<t<1$) yields $\tr(\Sigma_t) = D - t < D$.
OSS closes these low-trace shortcuts by construction (Section~\ref{sec:exp_geom}), while $d = D/K$ sets the effective-rank floor ($K=32, d=6$ on smooth low-DoF tasks; $K=4, d=48$ on Push-T; Section~\ref{sec:exp_gran}).

\subsection{Inner Layer: Rotated Orthogonal Frames (ROF)}
\label{sec:rof}

To avoid the $O(K)$ memory growth of replicating $1024$ random directions per block without inflating gradient variance, ROF builds one well-separated local frame offline and applies independent random rigid rotations per step.
In each $d$-dimensional subspace, we stack $R$ orthonormal bases (default $R=4$; denoted ROF$R$d and ROF4d) as $\bm{A}_0 = [\bm{B}_1, \dots, \bm{B}_R] \in \R^{d \times Rd}$ with $\bm{B}_r^\top \bm{B}_r = \I_d$.
Total directions per step are fixed at $M_{\mathrm{total}} = K \cdot Rd = RD$, giving $4D = 768 < 1024$ for $D=192$ world models and $4D = 1024$ for $D=256$ image models.

Every union of $R$ orthonormal bases forms an exact second-order tight frame ($\bm{A}_0 \bm{A}_0^\top = R\I_d$) that eliminates intra-basis clustering and fixes the quadratic potential.
To further suppress higher-order directional clustering beyond second-order tightness, we target the fourth-order ($p=4$) frame potential~\cite{ehler2011pframe}.
Since intra-basis quartic terms sum to $Rd$, minimizing the $4$-frame potential reduces to minimizing the mean cross-basis quartic potential~\cite{ehler2011pframe}:
\begin{equation}
  J(\bm{A}_0) = \frac{2}{R(R-1)} \sum_{1 \le r < s \le R} \sum_{i,j=1}^{d} \big((\bm{B}_r^\top \bm{B}_s)_{ij}\big)^4.
  \label{eq:quartic_pot}
\end{equation}
Because $J(\bm{A}_0)$ is left-rotation invariant and non-convex on $SO(d)^{R-1}$, we construct $\bm{A}_0$ once offline in float64 in two stages.
Fixing $\bm{B}_1^{(0)} = \I_d$ to remove global rotational redundancy, we greedily initialize each remaining basis $\bm{B}_r^{(0)}$ ($r=2,\dots,R$) by selecting from $256$ independent $\Haar(SO(d))$ draws the one that minimizes cross-basis quartic alignment with previously chosen bases.
Next, each adjustable basis ($r \ge 2$) is parameterized on $SO(d)$ via the matrix exponential $\bm{B}_r = \exp(\bm{S}_r)\bm{B}_r^{(0)}$, where $\bm{S}_r^\top = -\bm{S}_r$ is skew-symmetric.
Starting from $\bm{S}_r = \0$, unconstrained strong-Wolfe L-BFGS optimizes~\eqref{eq:quartic_pot} directly on $SO(d)$ without retraction and caches $\bm{A}_0$ for all tasks sharing $d$.
Across $d \in \{6, 8, 48\}$ at $R=4$, offline CPU solving finishes in under $4$~s and reduces $J(\bm{A}_0)$ by $23\%\text{--}52\%$.

At online step $n$, each subspace $k$ draws an independent rigid rotation $\bm{H}_{k,n} \sim \Haar(SO(d))$ via QR decomposition with sign and determinant correction to form $\bm{A}_{k,n} = \bm{H}_{k,n}\bm{A}_0$.
Given a batch of latent states $\{\bm{z}_{b,t}\}_{b=1}^B$, projecting $\bm{v}_{b,t,k} = \bm{W}_k \bm{z}_{b,t}$ yields 1D slices $s_{b,t,k,j} = (\bm{A}_{k,n}^\top \bm{v}_{b,t,k})_j$; evaluating $\EP(\cdot)$ over the $B$ samples gives the MIGReg loss:
\begin{equation}
  \LMIG = \frac{1}{T K (Rd)} \sum_{t=1}^T \sum_{k=1}^K \sum_{j=1}^{Rd} \EP\!\left(\{s_{b,t,k,j}\}_{b=1}^B\right).
  \label{eq:migreg}
\end{equation}
Rigid Haar rotation keeps $\bm{A}_{k,n}\bm{A}_{k,n}^\top = R\I_d$ and $J(\bm{A}_0)$ unchanged and ensures that each column is marginally uniform on $\Sphere^{d-1}$, so the estimator remains spherically unbiased as in randomized spherical quasi-Monte Carlo (QMC)~\cite{nguyen2024qmc}.

Figure~\ref{fig:architecture} and Table~\ref{tab:components} summarize the three-stage workflow.
Offline, we freeze $\{\bm{W}_k\}$ and solve~\eqref{eq:quartic_pot} once to cache $\bm{A}_0$ per subspace dimension $d$.
During training, each step projects the batch latents $\{\bm{z}_{b,t}\}$ into the $K$ subspaces, slices along rotated frames $\bm{A}_{k,n} = \bm{H}_{k,n}\bm{A}_0$ ($4D$ directions total), scores~\eqref{eq:migreg}, and updates $(\theta, \phi)$ via $\Lpred + \lambda \LMIG$.
At deployment, $\LMIG$ is removed for standard Euclidean CEM in $\R^D$.

\begin{table}[t]
  \centering
  \footnotesize
  \caption{Component progression and direction budgets ($D=192$)}
  \label{tab:components}
  \setlength{\tabcolsep}{2.2pt}
  \renewcommand{\arraystretch}{1.00}
  \begin{tabular*}{\columnwidth}{@{\extracolsep{\fill}\hspace{4pt}}lcccc@{\hspace{4pt}}}
    \toprule
    Method & Outer & Inner & Dir./Block & Total Dir. \\
    \midrule
    LeWM (SIGReg) & SFS & Rand1024 & 1024 & 1024 \\
    Sub-JEPA & RSS & Rand1024 & 1024 & $1024K$ (4096/32768) \\
    OSS + Rand1024 & OSS & Rand1024 & 1024 & $1024K$ (4096/32768) \\
    OSS + Rand4d & OSS & Rand4d & $4d$ & $4D = 768$ \\
    \textbf{MIGReg (Ours)} & \textbf{OSS} & \textbf{ROF4d} & $\bm{4d}$ & $\bm{4D = 768}$ \\
    \bottomrule
  \end{tabular*}
  \vspace{2.5pt}\par{\centering\scriptsize Parentheses: $K=4$ (Push-T) / $K=32$ (others); $K \cdot 4d = 4D$.\par}
\end{table}

%% file: sections/04_experiments.tex
\section{Experiments and Analysis}
\label{sec:experiments}

All local experiments run on a single NVIDIA A800 GPU across the four offline, reward-free $224 \times 224$ RGB control benchmarks from LeWM~\cite{maes2026lewm}: planar navigation (\textbf{Two-Room}), arm reaching (\textbf{Reacher}), block manipulation (\textbf{OGB-Cube}), and nonprehensile planar pushing (\textbf{Push-T}).
Every local model uses the exact LeWM backbone: a ViT-Tiny/14 encoder and a 6-layer causal Transformer predictor with $D=192$ and $L=3$.
Subspace variants are trained from scratch over seeds $3072\text{--}3074$ with $B=128$, $T=4$, AdamW at learning rate $5\times 10^{-5}$, and $\lambda=0.09$ for 10 epochs on Two-Room, Reacher, and Push-T, and 12 epochs on OGB-Cube; default partitions are $K=4, d=48$ on Push-T and $K=32, d=6$ on the other three tasks.
For closed-loop evaluation, zero-shot CEM runs in $\R^{192}$ under Euclidean goal distance with three-frame history, 300 candidates, 30 elites, 30 iterations, horizon 5, and up to 50 steps across 5 evaluation seeds $\times$ 50 paired episodes (250 per model); official public LeWM checkpoints (one per task) are evaluated locally under this same planning protocol.
Multi-seed scores report mean $\pm$ sample standard deviation (SD); image transfer settings appear in Section~\ref{sec:exp_transfer}.

\subsection{Main Control Performance}
\label{sec:exp_main}

\begin{table*}[t]
  \centering
  \footnotesize
  \caption{Closed-loop planning success rate (\%) across four visual control tasks}
  \label{tab:main_control}
  \setlength{\tabcolsep}{2.8pt}
  \renewcommand{\arraystretch}{1.00}
  \begin{tabular*}{\textwidth}{@{\extracolsep{\fill}\hspace{4pt}}llccccc@{\hspace{4pt}}}
    \toprule
    Category / Method & Source & Two-Room $\uparrow$ & Reacher $\uparrow$ & Push-T $\uparrow$ & OGB-Cube $\uparrow$ & Mean $\uparrow$ \\
    \midrule
    \multicolumn{7}{@{\hspace{4pt}}l}{\textit{Non-Gaussian (Reference)}} \\
    DINO-WM (w/ proprio.) & LeWM~\cite{maes2026lewm} Fig.~6 & 100.00 & --- & 92.00 & --- & --- \\
    DINO-WM (w/o proprio.) & LeWM~\cite{maes2026lewm} Fig.~6 & 100.00 & 79.00 & 74.00 & 86.00 & 84.75 \\
    PLDM & LeWM~\cite{maes2026lewm} Fig.~6 & 97.00 & 78.00 & 78.00 & 65.00 & 79.50 \\
    SMWM & SMWM~\cite{ivashkov2026smwm} T4 & 96.80 & 68.40 & 83.60 & 80.60 & 82.35 \\
    \midrule
    \multicolumn{7}{@{\hspace{4pt}}l}{\textit{Gaussian Regularization}} \\
    LeWM & Official~\cite{maes2026lewm}, local eval & 86.00 & 95.20 & 86.80 & 70.00 & 84.50 \\
    QQWorld & QQWorld~\cite{yu2026qqworld} T1 & \textbf{93.67} & 85.33 & 91.00 & 70.33 & 85.08 \\
    SD-JEPA & SD-JEPA~\cite{thil2026sdjepa} T1, best $k$ & 90.00 & 88.00 & \textbf{97.30} & 72.00 & 86.83 \\
    \midrule
    \multicolumn{7}{@{\hspace{4pt}}l}{\textit{Subspace Gaussian Regularization}} \\
    Sub-JEPA & Local train \& eval & 91.33 $\pm$ 1.15 & 95.73 $\pm$ 1.62 & 90.93 $\pm$ 0.83 & 74.27 $\pm$ 0.23 & 88.07 $\pm$ 0.51 \\
    OSS + Rand1024 & Local train \& eval & 93.47 $\pm$ 0.23 & 96.13 $\pm$ 1.01 & 93.60 $\pm$ 1.20 & 74.80 $\pm$ 2.62 & 89.50 $\pm$ 0.70 \\
    OSS + Rand4d & Local train \& eval & 92.53 $\pm$ 2.57 & 96.67 $\pm$ 1.22 & 91.47 $\pm$ 0.83 & \textbf{75.87 $\pm$ 0.83} & 89.13 $\pm$ 0.31 \\
    \textbf{MIGReg (Ours)} & Local train \& eval & 93.60 $\pm$ 1.06 & \textbf{96.80 $\pm$ 1.20} & 94.67 $\pm$ 0.61 & 75.20 $\pm$ 1.44 & \textbf{90.07 $\pm$ 0.25} \\
    \bottomrule
  \end{tabular*}
  \vspace{2.5pt}\par{\centering\scriptsize \textbf{Bold}: best under Gaussian regularization. Local rows report 3-seed mean $\pm$ SD.\par}
\end{table*}

Table~\ref{tab:main_control} shows that MIGReg reaches the highest four-task mean success among Gaussian-regularized models at $90.07 \pm 0.25\%$ with the lowest cross-seed variance.
Under the same planning protocol, MIGReg exceeds official LeWM at $84.50\%$ by $5.57$~percentage points (pp) and outperforms same-protocol local Sub-JEPA on every benchmark, with gains of $2.00$~pp overall, $+2.27$~pp on Two-Room, and $+3.73$~pp on Push-T.
Compared with external baselines, MIGReg achieves competitive control via a single drop-in regularizer without frozen backbones as in DINO-WM or auxiliary triplet losses, per-task progression-block tuning, and altered planning metrics as in SD-JEPA.

The controlled local progression separates the outer and inner design choices.
Replacing RSS with OSS (OSS + Rand1024) improves all four tasks and lifts mean success from $88.07\%$ to $89.50\%$.
Trimming random directions to $4d$ (OSS + Rand4d) removes $O(K)$ memory growth and keeps accuracy on smooth low-DoF tasks, but drops Push-T from $93.60\%$ to $91.47\%$ due to higher gradient noise.
Replacing random directions with ROF4d at the same $4d$ budget (MIGReg) recovers and lifts Push-T to $94.67 \pm 0.61\%$, $+3.20$~pp above OSS + Rand4d.
Overall, MIGReg surpasses OSS + Rand1024 at $90.07\%$ vs.\ $89.50\%$ with $5.3\text{--}42.7\times$ fewer directions and cuts cross-seed SD from $0.70\%$ to $0.25\%$.
Together, OSS delivers consistent outer geometric gains across tasks, while ROF4d restores contact-rich control and cross-seed stability at a compact $4D$ budget.

\subsection{Latent Representation Geometry}
\label{sec:exp_geom}

\begin{figure}[b!]
  \centering
  \includegraphics{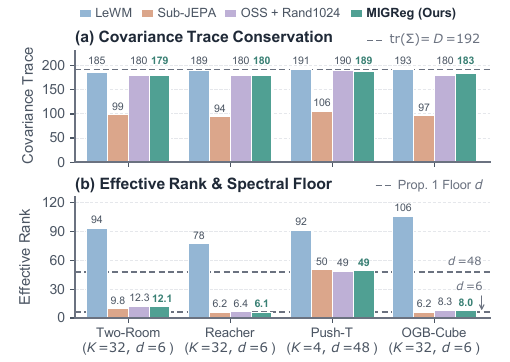}
  \caption{Latent covariance diagnostics on 700 shared trajectories: (a)~covariance trace $\tr(\Sigma)$ relative to $D=192$ and (b)~effective rank $\eRank(\Sigma)$ relative to the Proposition~\ref{prop:oss} floor $d$.}
  \label{fig:geometry}
\end{figure}

Figure~\ref{fig:geometry} reports covariance trace $\tr(\Sigma)$ and effective rank $\eRank(\Sigma)$ for frozen encoders on 700 shared trajectories and clarifies the geometric mechanisms behind Table~\ref{tab:main_control}.
LeWM maintains near-full trace of $185\text{--}193$ with high effective rank of $78\text{--}106$, yet scores lowest in control at $84.50\%$.
Sub-JEPA lowers $\eRank(\Sigma)$ but nearly halves $\tr(\Sigma)$ to $94\text{--}106$ on every task; switching only the outer geometry to OSS restores task means to $180\text{--}190$, and MIGReg holds $179\text{--}189$ at the $4d$ budget.
All 36 independently trained OSS and MIGReg models satisfy $\eRank(\Sigma) > d$ within $1.01d\text{--}2.25d$, matching the lower bound of Proposition~\ref{prop:oss}.
These diagnostics indicate two geometric failure modes: full-space over-constraint in LeWM and the overlap shortcut in random subspaces.

\begin{figure}[t!]
  \centering
  \includegraphics{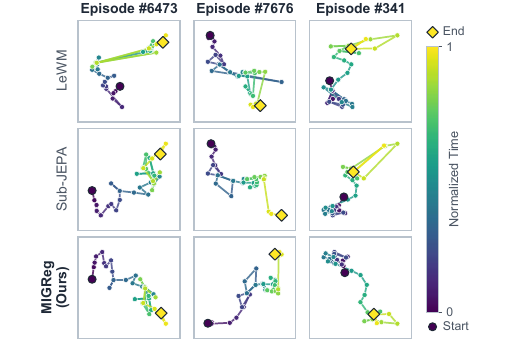}
  \caption{Independent UMAP projections of three paired Two-Room trajectories from frozen encoders (circle: start; diamond: end).}
  \label{fig:umap}
\end{figure}

Full-space isotropy spreads variance across high-rank directions ($\eRank(\Sigma) = 78\text{--}106$) and places nuisance variations or higher-order nonlinear expansions on the same scale as primary control variables.
This competes with dynamics prediction~\cite{xu2026goodviews} and distorts unweighted Euclidean CEM distances~\cite{kang2026anisowm}.
On 1000 shared trajectories, we measure temporal straightness as the cosine between consecutive latent velocities at strides $s=1$ and $s=5$.
On Two-Room, LeWM shows frequent reversals at $-0.30$ ($s=1$) and $-0.39$ ($s=5$); MIGReg produces much smoother latent paths at $-0.08$ and $-0.14$, ahead of Sub-JEPA, as reflected in the paired Two-Room UMAP trajectories in Fig.~\ref{fig:umap}.
Similar smoothness gains hold across the remaining benchmarks.
This deficit persists without unweighted CEM: even when supervised models learn feature weights, full-space regularization trails MIGReg on Push-T MLP probes in Table~\ref{tab:probes} ($2.5\times$ higher angle error at nearly twice the effective rank) and on planner-free image transfer in Table~\ref{tab:transfer}.

\begin{figure}[ht!]
  \centering
  \includegraphics{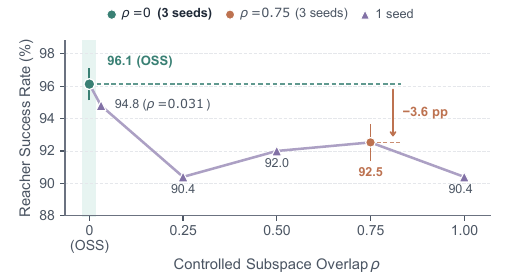}
  \caption{Controlled pairwise overlap sweep on Reacher ($K=32, d=6$, 1024 random directions/block).}
  \label{fig:overlap}
\end{figure}

In random subspaces, Sub-JEPA's nearly halved covariance trace is not harmless uniform rescaling, which would leave Euclidean cost rankings intact, but a result of spectral imbalance in the coverage operator $C$.
Across the 12 frozen $D=192$ RSS projections, the eigenvalues of $C$ range from near zero up to $3.7\text{--}4.0$ ($32\times 6$) and $2.9$ ($4\times 48$), lowering the trace floor $D/\lambda_{\max}(C)$ to $48\text{--}66$.
Together with $\tr(C\Sigma)=D$ and the low-trace construction $\Sigma_t$ in Section~\ref{sec:oss}, minimizing prediction MSE $\Lpred$ favors a low-norm shortcut: variance along heavily overlapped directions is weighted up to $4.0\times$ across blocks, so the encoder meets marginal block penalties at roughly half the total trace while under-covered directions remain vulnerable to collapse and random anisotropy.
OSS enforces $C = \I_D$ so every direction receives unit weight, which closes this shortcut and raises four-task success from $88.07\%$ to $89.50\%$.
To test this effect causally, we sweep uniform pairwise overlap $\rho \in \{0, 0.03125, 0.25, 0.5, 0.75, 1.0\}$ on Reacher ($K=32, d=6$, 1024 random directions/block) via $\bm{W}_i = \sum_j [G^{1/2}]_{ij}\bm{Q}_j$ with $G = (1-\sqrt{\rho})\I_K + \sqrt{\rho}\1\1^\top$ over orthonormal blocks $\{\bm{Q}_k\}$, where $0.03125 = d/D$ matches expected RSS overlap.
In Fig.~\ref{fig:overlap}, success peaks at $\rho=0$ with $96.13 \pm 1.01\%$, whereas at $\rho=0.75$ performance degrades on all three paired seeds, dropping by $3.60$~pp on average to $92.53 \pm 1.15\%$.
Eliminating inter-subspace overlap thus helps explain OSS's planning gains over RSS.

\subsection{Subspace Granularity and Task Physics}
\label{sec:exp_gran}

\begin{figure*}[t!]
  \centering
  \includegraphics{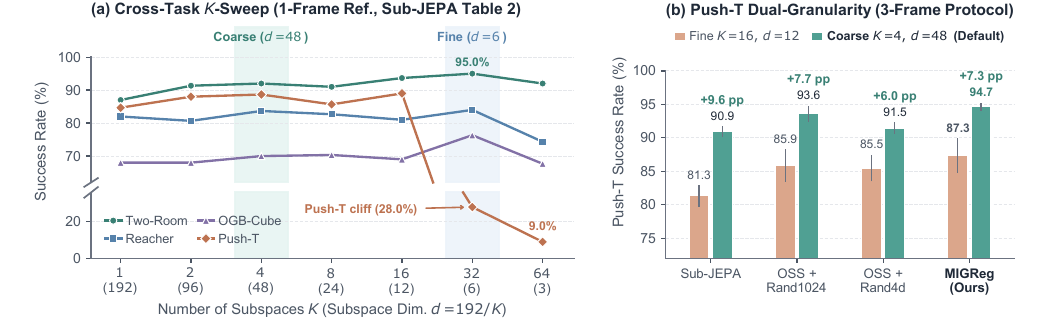}
  \caption{Subspace granularity vs.\ physical coupling. (a)~Seven-point $K$-sweep under the one-frame protocol~\cite{zhao2026subjepa}. (b)~Local three-frame Push-T comparison between fine ($K=16, d=12$) and coarse ($K=4, d=48$) partitions.}
  \label{fig:granularity}
\end{figure*}

Under OSS, off-diagonal block covariances remain unconstrained, and forward prediction naturally favors low-dimensional, easily predictable features.
As seen in Fig.~\ref{fig:geometry}(b), trained representations therefore settle close to the analytical effective-rank floor $d = D/K$ of Proposition~\ref{prop:oss}, making $d$ an explicit spectral capacity parameter: too large a $d$ re-introduces full-space over-constraint, and too small a $d$ can compress latent capacity below what complex dynamics require.
Figure~\ref{fig:granularity}(a) illustrates this trade-off using the seven-point $K$-sweep from Sub-JEPA Table~2~\cite{zhao2026subjepa} under its one-frame replanning protocol, kept separate from our three-frame scores.
Two-Room, Reacher, and OGB-Cube all peak at fine $K=32, d=6$ with $95.00\%$, $84.00\%$, and $76.33\%$ and decline only at $K=64, d=3$; Push-T, however, drops to $28.00\%$ at $d=6$ and $9.00\%$ at $d=3$.
Although Sub-JEPA attributed this drop to unreliable low-dimensional normality estimation~\cite{zhao2026subjepa}, the three other tasks reach their highest scores at the exact same $d=6$.
This divergence rules out a generic breakdown of 6D EP estimation and shows that the minimum viable subspace dimension depends on task physics.

To test this mechanism under our unified three-frame protocol, Fig.~\ref{fig:granularity}(b) compares Push-T at Sub-JEPA's fine partition ($K=16, d=12$) against the coarse partition ($K=4, d=48$).
Raising $d$ from $12$ to $48$ improves all 12 configuration--seed pairs by $4.8\text{--}11.2$~pp across all four methods.
Specifically, Sub-JEPA rises by $9.60$~pp from $81.33 \pm 1.62\%$ to $90.93 \pm 0.83\%$ with $48.5\%$ lower SD, and MIGReg rises by $7.33$~pp from $87.33 \pm 2.60\%$ to $94.67 \pm 0.61\%$ while cutting SD by $76.5\%$.

\begin{table}[ht!]
  \centering
  \footnotesize
  \caption{Push-T physical state readout (MLP NMSE $\downarrow$)}
  \label{tab:probes}
  \setlength{\tabcolsep}{1.8pt}
  \renewcommand{\arraystretch}{1.00}
  \begin{tabular*}{\columnwidth}{@{\extracolsep{\fill}\hspace{4pt}}lccc@{\hspace{4pt}}}
    \toprule
    Method & Agent Loc. $\downarrow$ & Block Loc. $\downarrow$ & Block Angle $\downarrow$ \\
    \midrule
    LeWM ($K=1$) & 0.0132 & 0.0100 & 0.0450 \\
    \midrule
    \multicolumn{4}{@{\hspace{4pt}}l}{\textit{Push-T Coarse ($K=4, d=48$, Default)}} \\
    Sub-JEPA & 0.0165\,$\pm$\,0.0019 & 0.0099\,$\pm$\,0.0025 & 0.0231\,$\pm$\,0.0053 \\
    OSS + Rand1024 & 0.0147\,$\pm$\,0.0017 & 0.0117\,$\pm$\,0.0010 & 0.0206\,$\pm$\,0.0039 \\
    OSS + Rand4d & 0.0135\,$\pm$\,0.0040 & 0.0105\,$\pm$\,0.0011 & 0.0246\,$\pm$\,0.0075 \\
    \textbf{MIGReg (Ours)} & \textbf{0.0121\,$\pm$\,0.0019} & \textbf{0.0088\,$\pm$\,0.0013} & \textbf{0.0179\,$\pm$\,0.0074} \\
    \textit{Ours vs.\ LeWM} & \textbf{$-$8.0\%} & \textbf{$-$11.3\%} & \textbf{$-$60.2\%} \\
    \midrule
    \multicolumn{4}{@{\hspace{4pt}}l}{\textit{Push-T Fine ($K=16, d=12$)}} \\
    Sub-JEPA & 0.0264\,$\pm$\,0.0055 & 0.0239\,$\pm$\,0.0050 & 0.1597\,$\pm$\,0.0386 \\
    OSS + Rand1024 & 0.0220\,$\pm$\,0.0051 & 0.0215\,$\pm$\,0.0053 & 0.1150\,$\pm$\,0.0437 \\
    OSS + Rand4d & 0.0262\,$\pm$\,0.0090 & 0.0267\,$\pm$\,0.0069 & 0.1624\,$\pm$\,0.0243 \\
    MIGReg & 0.0231\,$\pm$\,0.0092 & 0.0186\,$\pm$\,0.0017 & 0.0910\,$\pm$\,0.0157 \\
    \bottomrule
  \end{tabular*}
\end{table}

Frozen-encoder MLP probes on disjoint Push-T trajectories in Table~\ref{tab:probes} (three probe seeds per model) identify which physical variable fails under fine splitting.
At fine $K=16, d=12$ in the lower block of Table~\ref{tab:probes}, where $\eRank(\Sigma) \approx 12\text{--}14$, block-angle normalized MSE (NMSE) degrades severely to $0.0910\text{--}0.1624$, $2.0\text{--}3.6\times$ worse than LeWM's $0.0450$, with much smaller degradation in agent and block positions.
Raising $d$ to $48$ at $K=4$ in the upper block cuts block-angle error by over $80\%$ across all four subspace methods, including $85.6\%$ for Sub-JEPA and $80.3\%$ for MIGReg.
The optimum is also two-sided: full-space isotropy at $K=1$ degrades orientation error to $0.0450$, whereas coarse MIGReg achieves the lowest error on every physical target, cutting block-angle NMSE by $60.2\%$ relative to LeWM and $22.3\%$ relative to Sub-JEPA.
At both granularities, OSS + Rand4d has the worst angle error, and ROF4d cuts it by $27.2\%$ ($K=4$) and $44.0\%$ ($K=16$) at the same $4d$ budget, linking lower gradient noise to angle accuracy and the Push-T recovery in Table~\ref{tab:main_control}.

This contrast reflects the underlying task mechanics.
Two-Room, Reacher, and OGB-Cube are governed by low-DoF smooth translational or joint motion whose dynamics fit comfortably above a $d=6$ floor, while free cross-block covariances still allow modest expansion when needed (e.g., Two-Room to $\eRank \approx 12$).
Push-T, by contrast, is an underactuated nonprehensile planar pushing task with intermittent stick--slip contact modes that couple translation with periodic $SO(2)$ orientation~\cite{federico2025pushing}; representing these discontinuous rotational transitions smoothly demands a wider protected subspace.
Balancing the upper boundary against global over-constraint~\cite{xu2026goodviews,kang2026anisowm} and the lower boundary against dimensional collapse (Proposition~\ref{prop:oss}) motivates a practical two-regime granularity rule: a \emph{fine regime} ($d \approx 6\text{--}8$, e.g., $K=32, d=6$ at $D=192$) for smooth low-DoF tasks, and a \emph{coarse regime} ($d \approx D/4$, e.g., $K=4, d=48$) for rigid-body contact tasks involving planar rotation.

\subsection{Ablation Studies}
\label{sec:exp_eff}

\begin{figure}[ht!]
  \centering
  \includegraphics{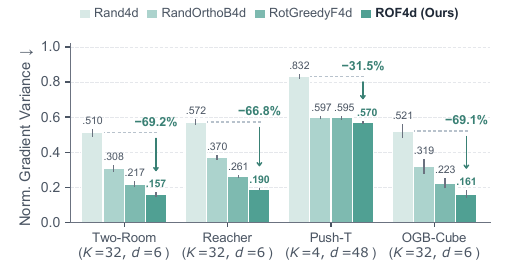}
  \caption{Normalized gradient variance of four $4d$ samplers across 144 frozen batches from 12 MIGReg models.}
  \label{fig:gradients}
\end{figure}

To isolate each layer of ROF4d, we freeze all 12 default MIGReg models over 144 batches with fixed embeddings and OSS projections and vary only the inner $4d$ sampler across Rand4d, four independent Haar bases (RandOrthoB4d, matching UnifOrtho~\cite{petrovic2026repulsive}), the pre-L-BFGS greedy layout (RotGreedyF4d), and full ROF4d.
Relative to a $2 \times 8192$-direction reference, normalized gradient variance drops monotonically across all four stages on every task (Fig.~\ref{fig:gradients}), and ROF4d achieves the lowest variance on all 144 batches.
Overall, ROF4d lowers variance by $31.5\%\text{--}69.2\%$ below Rand4d; cross-basis repulsion adds $4.6\%\text{--}49.6\%$ below RandOrthoB4d, and L-BFGS adds $4.3\%\text{--}28.0\%$ below RotGreedyF4d.

Table~\ref{tab:budget} sweeps $R \in \{2, 4, 8\}$ across 36 from-scratch models to evaluate the direction-budget trade-off.
Too few directions (ROF2d, 384 total) under-sample each subspace and leave higher gradient noise; training becomes less stable, with SD widening to $2.44\%$ on Two-Room and $1.07\%$ overall, and mean success falls to $89.33\%$.
Doubling the budget to ROF8d (1536 total) incurs twice the projection cost with diminishing statistical returns and no closed-loop gain at $89.47 \pm 0.25\%$.
ROF4d ($4D = 768$) provides the best accuracy--efficiency balance at $90.07 \pm 0.25\%$ mean success and already lowers Two-Room gradient MSE by $38.5\%$ relative to an $8d$ random sampler (Rand8d) at half the direction count.

\begin{table}[ht!]
  \centering
  \footnotesize
  \caption{Direction budget ablation under OSS ($R \in \{2, 4, 8\}$, success \%)}
  \label{tab:budget}
  \setlength{\tabcolsep}{2.5pt}
  \renewcommand{\arraystretch}{1.00}
  \begin{tabular*}{\columnwidth}{@{\extracolsep{\fill}\hspace{4pt}}lccc@{\hspace{4pt}}}
    \toprule
    Budget (Dir.) & ROF2d (384) & \textbf{ROF4d (768, Ours)} & ROF8d (1536) \\
    \midrule
    Two-Room $\uparrow$ & 91.87\,$\pm$\,2.44 & \textbf{93.60\,$\pm$\,1.06} & 92.13\,$\pm$\,1.15 \\
    Reacher $\uparrow$ & 95.60\,$\pm$\,0.40 & \textbf{96.80\,$\pm$\,1.20} & 96.53\,$\pm$\,1.67 \\
    Push-T $\uparrow$ & 94.13\,$\pm$\,1.01 & \textbf{94.67\,$\pm$\,0.61} & 93.33\,$\pm$\,1.29 \\
    OGB-Cube $\uparrow$ & 75.73\,$\pm$\,0.92 & 75.20\,$\pm$\,1.44 & \textbf{75.87\,$\pm$\,1.15} \\
    \midrule
    Mean $\uparrow$ & 89.33\,$\pm$\,1.07 & \textbf{90.07\,$\pm$\,0.25} & 89.47\,$\pm$\,0.25 \\
    \bottomrule
  \end{tabular*}
\end{table}

Because Sub-JEPA replicates $1024$ directions per block while MIGReg fixes total directions at $4D = 768$, their resource scaling diverges with $K$.
On an identical Push-T network across $K \in \{4, 16, 32\}$ (full training step on one A800), Sub-JEPA's peak memory grows linearly from $12.98$ to $18.56$~GiB ($+43.0\%$) and step time rises from $166.7$ to $186.2$~ms.
In contrast, MIGReg stays flat at $12.45\text{--}12.46$~GiB and $164.6\text{--}164.7$~ms (vs.\ LeWM's $12.45$~GiB, $164.5$~ms) and saves $32.9\%$ memory and $11.5\%$ time at $K=32$.

\subsection{Generalization to Static Image Representations}
\label{sec:exp_transfer}

To verify that MIGReg's gains reflect representation quality rather than sequential dynamics or CEM planning, we transfer it to static-image self-supervised learning, a non-sequential, planner-free visual domain.
Following the VISReg Imagenette protocol~\cite{wu2026visreg}, we pretrain ViT-Small/8 for 800 epochs at $D=256$, $B=256$, seed $3072$, and $1024$ directions, comparing SIGReg~\cite{balestriero2025lejepa} at $\lambda=0.02$, VISReg~\cite{wu2026visreg} at $\lambda=0.6$, and MIGReg using $K=32, d=8$, ROF4d, and $\lambda=0.02$.
In Table~\ref{tab:transfer}(a), MIGReg leads online accuracy at $91.03\%$ best and $89.81\%$ final while matching SIGReg's peak memory, and widens its margin in few-shot and compact readouts: it reaches $82.20\%$ at 5-shot, exceeding SIGReg by $5.77$~pp and VISReg by $1.69$~pp, and $80.82\%$ under 8D PCA, gaining $8.99$~pp and $2.78$~pp.
The wider 8D PCA and few-shot margins show that relaxing global isotropy keeps semantics compact instead of diluting them across nuisance directions.

\begin{table}[t!]
  \centering
  \footnotesize
  \caption{Static-image self-supervised transfer (ViT-Small/8, \% $\uparrow$)}
  \label{tab:transfer}
  \setlength{\tabcolsep}{2.5pt}
  \renewcommand{\arraystretch}{1.00}
  \begin{tabular*}{\columnwidth}{@{\extracolsep{\fill}\hspace{4pt}}lcccc@{\hspace{4pt}}}
    \toprule
    \multicolumn{5}{@{\hspace{4pt}}l}{\textit{(a) Imagenette Online, Few-Shot, and 8D Compact Readout}} \\
    Method & Best & Final & 1/5/10-shot & 8D PCA \\
    \midrule
    SIGReg~\cite{balestriero2025lejepa} & 90.06 & 87.18 & 51.62\,/\,76.43\,/\,82.88 & 71.82 \\
    VISReg~\cite{wu2026visreg} & 90.24 & 89.35 & 57.04\,/\,80.51\,/\,86.09 & 78.04 \\
    \textbf{MIGReg (Ours)} & \textbf{91.03} & \textbf{89.81} & \textbf{59.27\,/\,82.20\,/\,86.68} & \textbf{80.82} \\
    \midrule
    \multicolumn{5}{@{\hspace{4pt}}l}{\textit{(b) ADE20K 150-Class Frozen Linear Semantic Segmentation}} \\
    Method & mIoU & FWIoU & Pixel Acc. & mAcc \\
    \midrule
    Random init. & 1.42 & 15.24 & 33.15 & 2.66 \\
    SIGReg~\cite{balestriero2025lejepa} & 10.28 & 39.82 & 56.78 & 14.47 \\
    VISReg~\cite{wu2026visreg} & 10.87 & 41.07 & 57.87 & 15.20 \\
    \textbf{MIGReg (Ours)} & \textbf{11.48} & \textbf{41.63} & \textbf{58.35} & \textbf{15.99} \\
    \bottomrule
  \end{tabular*}
\end{table}

Transferring frozen patch features with a $1\times 1$ linear head to 150-class ADE20K segmentation~\cite{zhou2017ade20k} improves all four dense metrics in Table~\ref{tab:transfer}(b).
MIGReg reaches $11.48\%$ mIoU, exceeding SIGReg by $1.20$~pp and VISReg by $0.62$~pp, and also leads on FWIoU, pixel accuracy, and mean class accuracy (mAcc).
Outperforming both full-space SIGReg and scale--shape VISReg across global classification and dense segmentation at SIGReg's memory cost, without dynamics, actions, or CEM planning, shows that MIGReg improves general visual representation geometry beyond latent world models.

%% file: sections/05_conclusion.tex
\section{Conclusion}
\label{sec:conclusion}

Guided by the principle of preventing collapse with minimal interference in dynamics learning, we proposed MIGReg, a drop-in regularizer with zero trainable parameters combining OSS and ROF4d for end-to-end latent world models.
Applied only during training at a $K$-invariant $4D$ direction budget, MIGReg avoids both full-space over-constraint and overlap-induced trace compression.
We proved covariance trace conservation and two-sided effective-rank bounds under OSS (Proposition~\ref{prop:oss}), showed any inter-subspace overlap admits low-trace solutions, and formulated a two-regime granularity rule linking $d$ to task physical coupling.
Empirically, MIGReg reaches $90.07 \pm 0.25\%$ mean control success ($+5.57$~pp over official LeWM, $+2.00$~pp over Sub-JEPA), cuts Push-T block-angle error by $60.2\%$ relative to LeWM at LeWM's peak memory (up to $32.9\%$ below Sub-JEPA), and transfers to static-image classification and ADE20K segmentation.

Future work includes three main directions.
Rather than fixing $(K, d)$ from task heuristics, adapting subspace dimensions or heterogeneous block sizes online could better handle multi-object and variable-DoF scenes.
Extending orthogonal subspace splitting and structured frame sampling to non-Gaussian target distributions may also improve fit to multimodal dynamics.
Finally, deploying MIGReg on real-world robotic manipulation platforms will test its robustness under sensory noise, latency, and physical contact uncertainty.